%% file: main.tex
\pdfoutput=1

\documentclass[conference]{IEEEtran}
\usepackage{times}
\usepackage[numbers,sort&compress]{natbib}
\usepackage{multicol}
\usepackage{balance}
\usepackage[bookmarks=true]{hyperref}
\hypersetup{
  pdftitle={CLAMPS: Trans-Dimensional Uncertainty Calibration for Contact-Rich Tasks},
  pdfauthor={Lu\'is Marques, Dmitry Berenson}
}
\usepackage{amsmath}
\usepackage{amssymb}
\usepackage{upgreek}
\usepackage{graphicx}
\usepackage{wrapfig}
\usepackage{booktabs}
\usepackage[table]{xcolor}

\input{preamble}

\begin{document}

\title{CLAMPS: Trans-Dimensional Uncertainty Calibration for Contact-Rich Tasks\vspace{-8pt}}

\author{\IEEEauthorblockN{Lu\'is Marques and Dmitry Berenson}%
\IEEEauthorblockA{Robotics Department, University of Michigan, Ann Arbor, MI, USA. \{lmarques, dmitryb\}@umich.edu}}

\maketitle

\begin{abstract}
Planning reliably for contact-rich tasks benefits from calibrated state uncertainty estimates across both free space and lower-dimensional contact surfaces.
However, state uncertainty changes abruptly at contact in both shape and dimension, making it challenging to model.
While learning-based approaches can perform some contact tasks without explicit dynamics models, they lack formal coverage guarantees.
Conformal prediction (CP) enables provable finite-sample calibration without imposing distributional assumptions.
Yet existing CP methods do not maintain coverage across both free space and contact, include unsupported contact modes in their prediction regions, or become overconservative, preventing their use for planning under tight tolerances.
We present \ours{} (\oursLong{}), a method that transforms uncalibrated particle-based uncertainty estimates into tight, calibrated trans-dimensional prediction regions.
\ours{} prevents calibration from adding unsupported contact modes via a manifold-aware nonconformity score, adapts its prediction regions to the local uncertainty shape via per-particle ellipsoids, and prevents constructing extremely overconservative regions through a novel symmetric Mondrian group merging strategy.
Across simulated tilting marble maze and zero-chamfer peg-insertion tasks, \ours{} achieves the user-specified coverage in both free space and contact, shrinks prediction regions up to $6.25\times$ over calibrated baselines, and reaches $97\%$ and $98\%$ closed-loop planning success (vs.\ $68\%$ and $80\%$ for the best baselines).
\end{abstract}

\IEEEpeerreviewmaketitle

\section{Introduction}
\label{sec:introduction}

\looseness=-1 Reliable contact-rich manipulation with tight tolerances, such as zero-chamfer assembly or guiding objects through narrow passages, benefits from accurate state uncertainty estimates under model mismatch.
Although learning-based policies can perform contact-rich tasks such as peg insertion without explicit dynamics models~\cite{tang2023industreal}, they are limited by their training data and observability and provide no formal coverage guarantees.
While model-based planners can use simulators or learned dynamics models, these models can become unreliable under unmodeled lag, inaccurate friction estimates, grasp offsets, and disturbances~\cite{phillips2020planning,tang2023industreal}.
Poorly calibrated uncertainty estimates can lead to overconfident plans that risk collisions, drops, or wedging, or overly conservative plans that cause the planner to slow down or fail to find feasible paths.
However, estimating uncertainty in contact is challenging because contact induces discontinuous dynamics switches between free space and contact surfaces (flattening next-state uncertainty onto the contact surface), while uncertain object-dependent frictional properties reshape motion along the surface.
In-contact next-state uncertainty can be multimodal, anisotropic, and trans-dimensional, motivating the need for calibration procedures that separate contact modes and adapt to local uncertainty shapes.
\begin{figure}[t!]
  \centering
  \includegraphics[width=\columnwidth]{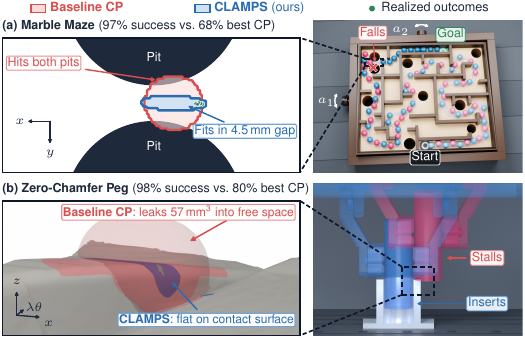}
  \caption{\ours{} (blue) calibrates trans-dimensional state uncertainty compared to baseline CP (\cite{marques2026capture}, coral), with realized outcomes in green (headers report the best CP baseline per task). \emph{(a)~Marble Maze}: the baseline's region overlaps both pits and the marble falls, whereas \ours{}'s narrower uncertainty-aligned region clears the $4.5\,\text{mm}$ passage. \emph{(b)~Zero-Chamfer Peg}: the baseline extends into a 3-D free-space volume and stalls on the rim, whereas \ours{} stays flat on the contact surface and inserts.}
  \label{fig:title}
\end{figure}

\looseness=-1 Recently, conformal prediction (CP)~\cite{vovk2022algorithmic,angelopoulos2023gentle} has been used to construct finite-sample prediction regions without distributional assumptions, yet existing CP methods heavily degrade under contact.
Marginal calibration pools free-space and contact transitions jointly, often becoming overconservative in one contact mode while being overly optimistic in the other.
Unimodal methods~\cite{marques2026lucca,messoudi2022ellipsoidal} fit one ellipsoid per query, bridging the empty space between multimodal outcomes (e.g., sticking versus sliding) with oversized regions.
Particle-centered balls~\cite{wang2023pcp} capture multimodality, but their ambient spheres extend off contact surfaces into free space, including unsupported contact modes in the prediction region and hindering low-tolerance planning.
While stratum-aware CP~\cite{marques2026capture} separates contact modes, it requires predefined configuration-space partitions and costly grid discretization, and its ambient scoring still includes unsupported contact modes.
Fundamentally, existing CP methods measure in-contact and free-space outcomes alike, disregarding how contact shapes and flattens state uncertainty.

Our key insight for overcoming the issues above is that contact decomposes the robot's configuration space into manifolds of differing dimension, each with a distinct uncertainty shape and scale, and using separate representations for each manifold allows for a more accurate uncertainty estimate.
For example, in peg insertion (Fig.~\ref{fig:title}b), the state uncertainty for a peg sliding along the socket rim is collapsed to a lower-dimensional contact surface, whereas pre-insertion uncertainty spans a full-dimensional free-space volume.
Building on this insight, we introduce \ours{} (\oursLong{}), a conformal calibration layer over particle-based state predictors that transforms their approximate state estimates into calibrated trans-dimensional prediction regions (Fig.~\ref{fig:title}).
Using only workspace signed distance and binary contact flags, \ours{} constructs tight, trans-dimensional prediction regions without requiring contact taxonomies or discrete grids (unlike~\cite{marques2026capture}).
\ours{} prevents calibration from adding unsupported contact modes via an infinite cross-mode penalty, fits per-particle ellipsoids that flatten onto contact surfaces while adapting to separate multimodal outcomes, and uses mode-specific decision trees with symmetric leaf merging to avoid extremely overconservative regions when data is sparse.
Our key contributions are:
\begin{enumerate}
  \item A manifold-aware score that prevents calibration from including unsupported contact modes.
  \item Per-particle local ellipsoids and split-free symmetric leaf merging for adaptive, volume-efficient prediction regions without producing extremely overconservative bounds under sparse data.
  \item Simulated marble maze and zero-chamfer peg evaluations showing tighter prediction regions, substantially fewer unsupported contact modes, and higher planning success relative to uncalibrated and conformal baselines.
\end{enumerate}

\section{Key Related Work}
\label{sec:related-work}

\looseness-1 
\textbf{Local and particle conformal prediction.}
CP enables the construction of finite-sample prediction regions probabilistically guaranteed to contain future outcomes~\cite{vovk2022algorithmic,angelopoulos2023gentle}.
Mondrian CP partitions inputs by prediction accuracy via trees~\cite{cabezas2025locart}, difficulty bins~\cite{bostrom2020mondrian}, or overlapping bins~\cite{bostrom2026overlapping}, yet overly fine partitions leave sparse groups with $+\infty$ thresholds.
While~\cite{ding2023clustered} proposes heuristically pooling rare groups on an extra split, we merge sparse groups symmetrically during calibration without requiring additional splits.
\PCP{}~\cite{wang2023pcp} places isotropic balls around particle predictions, while~\cite{messoudi2022ellipsoidal} fits one ellipsoid per query. Both include unsupported contact modes, whereas we separate region construction per mode and fit a local uncertainty ellipsoid per particle.

\looseness-1 \textbf{Calibrated uncertainty in robotics and contact.}
Contact induces stratified configuration spaces~\cite{goodwine2002stratified} and trans-dimensional dynamics~\cite{phillips2020planning,koval2017implicit}, making state uncertainty hard to estimate under mismatch.
In robotics, CP has calibrated dynamic-agent forecasts~\cite{lindemann2023safe,dixit2023adaptive} and state-dependent dynamics with local Gaussians~\cite{marques2026lucca}.
Closest to our work, \CaPTURe{}~\cite{marques2026capture} calibrates across contact modes, but requires a predefined contact-stratum taxonomy with known mode geometry and uses ambient scoring on discrete grids, limiting scalability and including unsupported contact modes in its regions.
We use workspace signed distance and binary contact flags to construct continuous, mode-separated trans-dimensional regions.

\section{Problem Statement}
\label{sec:problem}

\begin{figure*}[t!]
  \centering
  \includegraphics[width=\textwidth]{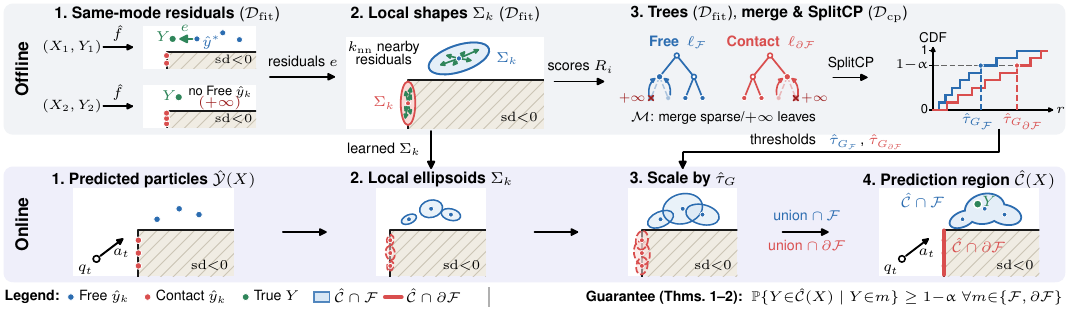}
  \caption{Overview of \ours{}. \emph{Top (offline):} On $\fitset$, each transition compares $\CPoutput$ to its nearest same-mode particle $\particle^*$ (e.g., $(X_1,Y_1)$ gives residual $e$, while $(X_2,Y_2)$ has none and scores $+\infty$). Finite residuals fit covariances $\Sigma_k$, and finite scores $\scoreVal_i$ fit mode trees $\leaf_{\freeset}, \leaf_{\contactset}$, before symmetric merging $\mergeRule$. SplitCP on $\cpset$ yields thresholds $\CPthreshold_{\mergedGroup}$. \emph{Bottom (online):} Predicted particles $\cloud(\CPinput)$ form $\Sigma_k$ ellipsoids scaled by $\CPthreshold_{\mergedGroup}$ whose union gives $\CPregion(\CPinput)$ with per-mode coverage $\ge 1 - \failureRate$.}
  \label{fig:pipeline}
\end{figure*}

\looseness-1 
Let $\config\in \Cspace$ denote the robot's $d$-dimensional configuration.
Given a geometric model of the robot and obstacles, $\signedsep(\config) \in \mathbb{R}$ measures the minimum workspace separation between the robot at $\config$ and the static obstacles (positive when separated, zero at contact, negative in penetration).
The feasible space $\Cfeas := \{\config \in \Cspace : \signedsep(\config) \ge 0\}$ decomposes into two \emph{contact modes}, $\Cfeas = \freeset \sqcup \contactset$, indicated by $\mode(\config) \in \{\freeset, \contactset\}$: $d$-D free space $\freeset$ and $\le (d - 1)$-D contact boundary $\contactset$. Formally,
\begin{equation}
\freeset = \{\config \in \Cspace : \signedsep(\config) > 0\},\ \contactset = \{\config \in \Cspace : \signedsep(\config) = 0\}.
\label{eq:feasible}
\end{equation}

The robot evolves via \textit{unknown} stochastic dynamics $\state_{t+1} \sim \trueDyn(\state_t, \action_t)$, where $\action_t$ is the action and $\state_t$ augments $\config_t$ with dynamical variables (e.g., velocity or board tilt).
Because collisions and contact modes are defined on $\Cfeas$,\footnote{\looseness-1 Penetrating configurations ($\signedsep(\config) < 0$) map to $\contactset$ via nearest-point projection. When exact geometry is unknown, a contact flag assigns $\mode(\cdot)$.} we focus on predicting next configurations $\CPoutput := \config_{t+1} \in \Cfeas$ from $\CPinput := (\state_t, \action_t)$ (or available observations and $\action_t$).
Because contact introduces discontinuous switches between free motion and sticking or sliding on obstacles, the conditional distribution $\Prob(\CPoutput \mid \CPinput)$ is multimodal and \emph{trans-dimensional}, spanning $d$-D $\freeset$ and $\le (d - 1)$-D $\contactset$~\cite{phillips2020planning,marques2026capture}.
We build on an arbitrary particle-based predictor $\approxDyn$ that draws $L$ candidate next configurations $\cloud(\CPinput) = (\particle_1, \dots, \particle_L) \in \Cfeas^L$.
Under noise and dynamics mismatch, the uncalibrated distribution of predicted particles $\cloud(\CPinput)$ can be overconfident (risking collisions or jamming) or overly conservative (causing the planner to time out or fail to clear narrow passages).
To construct a \textit{calibrated} $\approxDyn$ that returns prediction regions containing $\CPoutput$ at a user-set probability, without imposing strong assumptions on $\trueDyn$, we use a dataset of $n$ transitions $\calibset := \{(\CPinput_i, \CPoutput_i)\}_{i=1}^n$ where:

\begin{assumption}[Exchangeability]
\label{ass:exchangeable} $\calibset$ and the unseen test-time transition $(\CPinput_{n+1}, \CPoutput_{n+1})$ are exchangeable.
\end{assumption}

Since $\approxDyn$ draws $\cloud(\CPinput_i)$ independently from the same conditional distribution given $\CPinput_i$, $(\CPinput_i, \cloud(\CPinput_i), \CPoutput_i)_{i=1}^{n+1}$ is also exchangeable.

\looseness-1 
\textbf{Problem.}
Given a user-set acceptable failure rate $\failureRate \in (0, 1)$, we seek a prediction region $\CPregion(\CPinput) \subseteq \Cfeas$ that reliably contains the unknown next configuration $\CPoutput_{n+1}$ during both free-space and in-contact motion.
Because contact changes the underlying dynamics (blocking motion into contact surfaces while introducing friction, stiction, and impact) and often makes motion more challenging to model than in free space, the prediction accuracy of $\approxDyn$ can change sharply across modes.
Since standard \emph{marginal coverage} $\Prob\{\CPoutput_{n+1} \in \CPregion(\CPinput_{n+1})\} \ge 1 - \failureRate$ pools free-space and contact transitions jointly, it can overcover free space while undercovering contact, or vice versa.
To guarantee reliable uncertainty estimates in both regimes for planning, we instead require finite-sample coverage in each mode $m \in \{\freeset, \contactset\}$:
\begin{equation}
\Prob\bigl\{\CPoutput_{n+1} \in \CPregion(\CPinput_{n+1}) \mid \CPoutput_{n+1} \in m\bigr\} \ge 1 - \failureRate.
\label{eq:mode-coverage}
\end{equation}
However, a predictor can satisfy~\eqref{eq:mode-coverage} trivially by returning $\CPregion(\CPinput) = \Cfeas$, which is uninformative for planning.
A useful contact-rich uncertainty predictor should therefore pair~\eqref{eq:mode-coverage} with three desiderata:
\deslabel{des:d1}{D1}~\textbf{Locally adaptive tightness:} $\CPregion(\CPinput)$ adapts to $\CPinput$ (tighter where $\approxDyn$ is accurate, wider where it is less accurate) and remains tight in each mode's intrinsic measure (e.g., volume and surface area in 3-D) to enable motion through narrow areas.
\deslabel{des:d2}{D2}~\textbf{No cross-mode leakage:} $\CPregion(\CPinput)$ does not include configurations in a mode $m$ where $\Prob(\CPoutput \mid \CPinput)$ has no support, i.e., $\Prob(\CPoutput \in m \mid \CPinput) = 0$.
\deslabel{des:d3}{D3}~\textbf{Non-triviality:} $\CPregion(\CPinput)$ does not collapse to full-mode regions (the entire $\freeset$ or $\contactset$), even when calibration data is scarce.
Together,~\eqref{eq:mode-coverage} and (\ref{des:d1})--(\ref{des:d3}) enable effective uncertainty-aware planning.

\section{Background: Conformal Prediction}
\label{sec:background}

CP constructs finite-sample prediction regions without imposing distributional assumptions on state transitions~\cite{vovk2022algorithmic}.

\textbf{Split conformal prediction (SplitCP).}
Given a nonconformity score $\scoreFunc(\CPinput, \cloud, y) \in [0, +\infty]$, which is smaller when $y$ agrees with $\cloud$, let $\scoreVal_i := \scoreFunc(\CPinput_i, \cloud(\CPinput_i), \CPoutput_i)$ on $\calibset$ and $\CPthreshold$ be the $\lceil (1 - \failureRate)(n + 1) \rceil$-th smallest entry of $\{\scoreVal_i\}_{i=1}^n \cup \{+\infty\}$.
Under Ass.~\ref{ass:exchangeable}, $\CPregion(\CPinput_{n+1}) := \{y \in \Cfeas : \scoreFunc(\CPinput_{n+1}, \cloud(\CPinput_{n+1}), y) \le \CPthreshold\}$ satisfies $\Prob\{\CPoutput_{n+1} \in \CPregion(\CPinput_{n+1})\} \ge 1 - \failureRate$. Yet, pooling $\scoreVal_i$ across modes can undercover free space or contact when uncertainty differs sharply across them.

\looseness=-1 \textbf{Probabilistic conformal prediction (\PCP{})~\cite{wang2023pcp}.}
\PCP{} applies SplitCP with ambient score $\scoreFunc(\CPinput, \cloud(\CPinput), y) = \min_{k \in \{1,\dots,L\}} \norm{y - \particle_k}$, forming equal-radius balls that cannot adapt locally~(\ref{des:d1}) and extend from $\contactset$ into $\freeset$ even when true support stays in $\contactset$~(\ref{des:d2}), leading to overly conservative plans.

\textbf{Mondrian CP.}
Since non-trivial pointwise coverage $\Prob\{\CPoutput_{n+1} \in \CPregion(\CPinput_{n+1}) \mid \CPinput_{n+1}\} \ge 1 - \failureRate$ is impossible~\cite{vovk2022algorithmic}, Mondrian CP partitions $(\CPinput, y)$ into groups $\cat(\CPinput, y) \in \mathcal{J}$ and runs SplitCP per group $\mathcal{I}_j := \{i \le n : \cat(\CPinput_i, \CPoutput_i) = j\}$ to yield $\CPthreshold_j$ and $\CPregion(\CPinput_{n+1}) := \{y \in \Cfeas : \scoreFunc(\CPinput_{n+1}, \cloud(\CPinput_{n+1}), y) \le \CPthreshold_{\cat(\CPinput_{n+1}, y)}\}$ with \textit{group-conditional coverage}
\begin{equation}
\Prob\bigl\{\CPoutput_{n+1} \in \CPregion(\CPinput_{n+1}) \mid \cat(\CPinput_{n+1}, \CPoutput_{n+1}) = j\bigr\} \ge 1 - \failureRate.
\label{eq:mondrian}
\end{equation}
Here $\scoreFunc$ and $\cat$ govern (\ref{des:d1})--(\ref{des:d3}): ambient scores inflate regions or leak across modes, while overly fine groups yield small $\abs{\mathcal{I}_j}$ and trivial $\CPthreshold_j = +\infty$ full-mode collapse.

\section{Method: \ours}
\label{sec:method}

\ours{} combines a mode-separated score, per-particle local ellipsoids, and symmetric Mondrian group merging (Fig.~\ref{fig:pipeline}).

\subsection{Mode-Separated Conformal Regions}
\label{sec:method-general}

Existing CP methods score candidates with an ambient $d$-D metric, assigning finite scores between configurations in different modes~\cite{marques2026capture,wang2023pcp,marques2026lucca}. This lets calibration expand $\CPregion$ into a mode where $\approxDyn$ places no support.
Instead, we score each candidate against $\cloud(\CPinput)$ using a within-mode distance $d_{\mathrm{loc}}(\CPinput, \particle, y) \in [0, +\infty]$ and $+\infty$ across modes:
\begin{equation}
\scoreFunc_{\mathrm{mode}}(\CPinput, \cloud, y) := \min_{\particle \in \cloud}
\begin{cases}
  d_{\mathrm{loc}}(\CPinput, \particle, y), & \mode(\particle) = \mode(y), \\
  +\infty, & \text{otherwise.}
\end{cases}
\label{eq:same-mode-score}
\end{equation}
When $\approxDyn$ places no particles in mode $m$, every $y \in m$ scores $+\infty$ and exceeds any finite threshold, so $\CPregion(\CPinput) \cap m = \emptyset$.
Thus, whenever $\CPthreshold_j < +\infty$, calibration never introduces unsupported modes, and leakage relative to $\trueDyn$ occurs only if $\cloud(\CPinput)$ wrongly contains a particle in $m$. We consider $\CPthreshold_j = +\infty$ in Sec.~\ref{sec:method-ellipsoids}.

While this addresses cross-mode leakage~(\ref{des:d2}), uncertainty scales can still differ sharply between modes and across $\CPinput$.
Hence, we set $\cat(\CPinput, y) := (\mode(y), \leaf_{\mode(y)}(\CPinput)) \in \mathcal{J}$ via separate partitions $\leaf_{\freeset}, \leaf_{\contactset}$ so groups never mix modes and match each mode's scale.
Applying Mondrian CP with $\scoreFunc_{\mathrm{mode}}$ and $\cat$ maps every $y \in m$ to $j = (m, \leaf_m(\CPinput))$, giving the mode-$m$ slice
\begin{equation}
\CPregion(\CPinput) \cap m = \bigl\{y \in m : \scoreFunc_{\mathrm{mode}}(\CPinput, \cloud(\CPinput), y) \le \CPthreshold_j\bigr\}.
\label{eq:transdim-region}
\end{equation}
We split $\calibset$ into disjoint $\fitset$ (for $d_{\mathrm{loc}}, \leaf_m$) and $\cpset$ (for $\CPthreshold_j$) to preserve exchangeability:

\begin{theorem}[Mode- and group-conditional coverage]
\label{thm:mode-coverage}
Under Ass.~\ref{ass:exchangeable}, fitting $d_{\mathrm{loc}}, \leaf_m$ on $\fitset$ and calibrating $\CPthreshold_j$ on $\cpset$ gives~\eqref{eq:transdim-region} with group- and mode-conditional coverage.
\end{theorem}

\begin{IEEEproof}
Since $\scoreFunc_{\mathrm{mode}}$ and $\cat$ are fixed given $\fitset$, $\cpset$ remains exchangeable. Thus Mondrian CP~\cite{vovk2022algorithmic,angelopoulos2024theoretical} gives~\eqref{eq:mondrian}, and averaging over each mode's groups yields~\eqref{eq:mode-coverage}.
\end{IEEEproof}

\subsection{Local Ellipsoids and Group Merging}
\label{sec:method-ellipsoids}

\looseness-1 \textbf{Per-particle local ellipsoids.}
Isotropic particle-centered balls~\cite{wang2023pcp} ignore the directional collapse of state uncertainty normal to contact surfaces, while fitting a single covariance per query~\cite{messoudi2022ellipsoidal,marques2026lucca} bridges across multimodal outcomes and overly inflates prediction regions.
We instead define $d_{\mathrm{loc}}$ by fitting a local ellipsoid around each predicted particle using same-mode residuals in $\fitset$ with similar features.
Let $\Delta(y, \particle)$ denote the within-mode residual vector from $\particle$ to $y$.
For each $(\CPinput_i, \CPoutput_i) \in \fitset$ whose predicted particles $\cloud(\CPinput_i)$ contain at least one same-mode particle, let $\particle_i^*$ be the closest same-mode particle in $\cloud(\CPinput_i)$ to $\CPoutput_i$ and store the residual $e_i := \Delta(\CPoutput_i, \particle_i^*)$.
For each $\particle_k \in \cloud(\CPinput)$, let $\mathcal{N}_k$ be the $\knn$ same-mode $\fitset$ entries with $(\CPinput_i, \particle_i^*)$ nearest $(\CPinput, \particle_k)$. With a small numerical regularizer $\varepsilon_0 > 0$, our covariance $\Sigma_k$ and metric $d_{\mathrm{loc}}$ are
\begin{equation}
\Sigma_k := \frac{1}{\abs{\mathcal{N}_k}} \sum_{i \in \mathcal{N}_k} e_i e_i^\transpose + \varepsilon_0^2 I,\quad d_{\mathrm{loc}} := \norm{\Delta(y, \particle_k)}_{\Sigma_k^{-1}}.
\label{eq:ellipsoid}
\end{equation}
\looseness=-1 Using this local distance within~\eqref{eq:same-mode-score}, $\CPregion(\CPinput) \cap m$ becomes a union of per-particle ellipsoids (each with its own size and orientation) that flatten along contact surfaces and adapt to separate multimodal outcomes, reducing bridging between them.

\looseness=-1 \textbf{Symmetric group merging.}
In Mondrian CP, group $j$ returns $\CPthreshold_j = +\infty$ whenever fewer than $\lceil (1 - \failureRate)(\abs{\mathcal{I}_j} + 1) \rceil$ calibration scores are finite. Normally this occurs only with too few calibration points (or too fine groups), but with~\eqref{eq:same-mode-score} it also arises when enough transitions incur $+\infty$ wrong-mode scores.
Pooling groups on an extra split~\cite{ding2023clustered} leaves $\cpset$ thresholds potentially infinite, while naively merging on $\cpset$ alone breaks exchangeability.
To avoid this, we count candidate $(\CPinput_{n+1}, y)$ alongside $\cpset$: for any $y \in \Cfeas$, let $\bag_y \in \mathbb{N}_0^{\abs{\mathcal{J}} \times 2}$ tabulate each group's total and finite-score counts over $\cpset$ and $(\CPinput_{n+1}, y)$. Given $\fitset$, a fixed count-based rule $\mergeRule(\bag_y)$ partitions $\mathcal{J}$. Let $\mergedGroup_y \in \mergeRule(\bag_y)$ ($\mergedGroup_y \subseteq \mathcal{J}$) contain $\cat(\CPinput_{n+1}, y)$, and replace $\CPthreshold_j$ in~\eqref{eq:transdim-region} with SplitCP threshold $\CPthreshold_{\mergedGroup_y}$ over $\cpset$ points in $\mergedGroup_y$.

\begin{theorem}[Merged-group coverage]
\label{thm:merge-coverage}
Under Ass.~\ref{ass:exchangeable}, for any count-based $\mergeRule$, the realized merged group $\mergedGroup_{\CPoutput_{n+1}}$ satisfies
\begin{equation}
\Prob\bigl\{\CPoutput_{n+1} \in \CPregion(\CPinput_{n+1}) \mid \mergedGroup_{\CPoutput_{n+1}}, \fitset\bigr\} \ge 1 - \failureRate.
\label{eq:merge-coverage}
\end{equation}
If $\mergeRule$ only merges groups within the same mode ($\freeset$ or $\contactset$), per-mode coverage~\eqref{eq:mode-coverage} also holds.
\end{theorem}

\begin{IEEEproof}
Fix $\fitset$ and condition on the unordered bag of calibration and test triples $\{(\CPinput_i, \cloud(\CPinput_i), \CPoutput_i)\}$. Because $\bag_{\CPoutput_{n+1}}$ depends only on unordered counts, this fixes the merged partition $\mergeRule(\bag_{\CPoutput_{n+1}})$, while transition $n{+}1$ stays exchangeable with the calibration points in $\mergedGroup_{\CPoutput_{n+1}}$~\cite{kuchibhotla2020exchangeability}. At $y = \CPoutput_{n+1}$, $\CPregion(\CPinput_{n+1})$ uses $\CPthreshold_{\mergedGroup_{\CPoutput_{n+1}}}$, so SplitCP~\cite{vovk2022algorithmic,angelopoulos2024theoretical} gives~\eqref{eq:merge-coverage}, and averaging over same-mode groups and $\fitset$ yields~\eqref{eq:mode-coverage}.
\end{IEEEproof}

\looseness=-1 Because candidate $y$ only increments its group's total count (and finite count when $\scoreFunc_{\mathrm{mode}} < +\infty$), at most $2\abs{\mathcal{J}}$ distinct tables $\bag_y$ arise, precomputed offline for $O(1)$ lookup.

\subsection{Example Implementation of \ours}
\label{sec:method-impl}

\looseness-1 Each $\leaf_m$ is a regression tree~\cite{cabezas2025locart} predicting finite scores $\scoreVal_i$ from $\CPinput_i$. Using $\bag_y$, $\mergeRule$ prunes top-down: a split stays only if each child holds $\ge \lceil (1 - \failureRate)\, N \rceil + 1$ finite scores among its $N$ counted points (ensuring enough finite $\cpset$ scores even if the test point scores finite). Otherwise, it merges descendants into the parent. Same-mode merges preserve~\eqref{eq:mode-coverage} via Thm.~\ref{thm:merge-coverage}, and thresholds stay finite whenever each mode root has enough finite scores. We roll the described one-step calibration over model predictive control (MPC) horizons heuristically, without claiming multi-step guarantees.

\section{Experiments}
\label{sec:experiments}

\looseness=-1 We evaluate \ours{} at $\failureRate = 0.1$ to test whether it achieves per-mode coverage~\eqref{eq:mode-coverage} with tighter regions~(\ref{des:d1}), reduced cross-mode leakage~(\ref{des:d2}), no full-mode collapse~(\ref{des:d3}), and higher planning success. We compare against four baselines: \NoCP{} (uncalibrated regions fitted to $\approxDyn$ particles alone), \PCP{}~\cite{wang2023pcp} (marginal ambient balls), \LUCCa{}~\cite{marques2026lucca} (local single Gaussian), and \CaPTURe{}~\cite{marques2026capture} (gridded stratum CP), and one ablation, \Ball{} (ours with $\Sigma_k = I$), all tuned on $\fitset$ for minimum median size. We use $L = 32$ predicted particles and split $\calibset$ with $60\%$ in $\fitset$ across all experiments.

\subsection{Marble on a Tilting Board (NVIDIA Newton)}
\label{sec:exp-marble}

\looseness=-1 We evaluate on a 2-D tilting marble labyrinth (Fig.~\ref{fig:title}a) inspired by BRIO~34000 with $4.5\,\text{mm}$ minimum pit clearance, where actions are tilt-motor velocities (see~\cite{marques2026capture} for dynamics details).
Limited tilt actuation and marble momentum make multi-step uncertainty estimation important, while pits mean undercoverage can lead to unrecoverable trajectories and overconservatism can slow progress through narrow passages.
$\approxDyn$ overestimates the tilt actuation of one axis by $25\%$, and external disturbances are applied to both $\approxDyn$ and $\trueDyn$.

\begin{figure}[b!]
  \centering
  \includegraphics[width=\columnwidth]{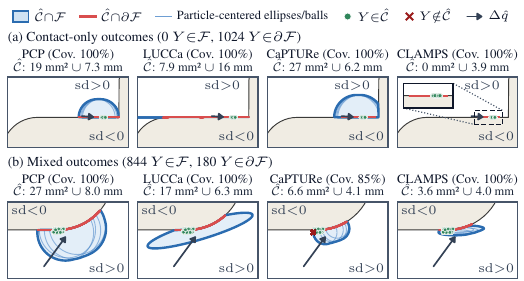}
  \caption{2-D marble regions $\CPregion$ (arrow $\Delta\hat{q}$: predicted motion from $\config_t$). (a)~Rounded corner: \ours{} stays on $\contactset$ while baselines leak into $\freeset$ and overshoot. (b)~Curved wall: \ours{} aligns ellipses ($100\%$ cov.) while \PCP{}/\LUCCa{} are overly conservative and \CaPTURe{} undercovers.}
  \label{fig:marble-regions}
\end{figure}

\looseness=-1 Calibrating on $\abs{\calibset} = 30{,}569$ transitions and evaluating $8\text{k}$ cases (Table~\ref{tab:marble-regions}), we report coverage, median paired non-empty size ratio vs.\ \ours{} (\emph{Size}), and single-mode leakage (\emph{Leak}). \NoCP{} undercovers both modes, \PCP{} undercovers $\freeset$ and overcovers $\contactset$, and \LUCCa{}/\CaPTURe{} overcover $\contactset$ with substantial leakage. \ours{} meets~\eqref{eq:mode-coverage}, reduces leakage to the predictor's floor~(\ref{des:d2}, matching \NoCP{}), and is tighter than all calibrated baselines and \Ball{}~(\ref{des:d1}). In Fig.~\ref{fig:marble-regions}, \ours{} stays on $\contactset$ at corners and hugs curved walls, while baselines leak into $\freeset$ or undercover~(\ref{des:d1})--(\ref{des:d2}).
\begin{table}[b!]
  \centering
  \caption{One-step marble maze regions ($8\text{k}$ test cases, $1{,}024$ true outcomes per case).}
  \label{tab:marble-regions}
  {\footnotesize\setlength{\tabcolsep}{4.6pt}
  \input{generated/marble_regions_table}}
\end{table}

\looseness=-1 Table~\ref{tab:marble-planning} evaluates MPC minimizing goal distance and pit overlap over $\CPregion$ ($100$ episodes).
Mode-wide (\NoCP{}) or local (\CaPTURe{}, Fig.~\ref{fig:marble-regions}b) undercoverage drops the marble into pits, while overly conservative regions cause \Ball{}, \PCP{}, and \LUCCa{} to time out.
\ours{} reaches $97\%$ success, outperforming all baselines ($p < 0.001$).
\begin{table}[t!]
  \centering
  \caption{Marble labyrinth planning (100 episodes, $60\text{ s}$ timeout).}
  \label{tab:marble-planning}
  {\scriptsize\setlength{\tabcolsep}{1.2pt}
  \input{generated/marble_planning_table}}
\end{table}

\subsection{Low-Tolerance Peg Insertion (NVIDIA Newton)}
\label{sec:exp-peg}

\looseness=-1 We evaluate $16\,\text{mm}$ zero-chamfer peg insertion~\cite{tang2023industreal} in $\mathrm{SE}(2)$ ($\config_t = (x_t, z_t, \theta_t)$, $5\,\text{Hz}$ control). Zero-chamfer assembly couples translation and rotation in $\mathrm{SE}(2)$, so small rim misalignments wedge the peg.
To test robustness under growing mismatch, we evaluate six cumulative levels: \emph{0: Matched} ($\approxDyn = \trueDyn$), \emph{1: +Dyn.} (higher friction, $2\times$ noise), \emph{2: +Start} (initial pose perturbations), \emph{3: +Payl.} (uncertain payload mass), \emph{4: +Grasp} (in-hand grasp offset), and \emph{5: +Hole} (uncertain socket pose).

\begin{figure}[t!]
  \centering
  \includegraphics[width=\columnwidth]{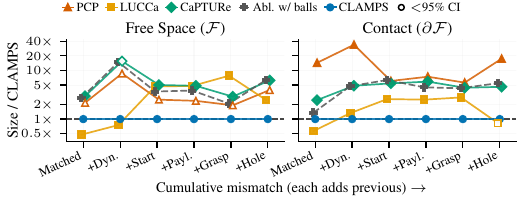}
  \caption{Peg insertion size ratio vs.\ \ours{} ($10\text{k}$ cases each). Lower implies tighter regions, with hollow markers indicating coverage below the $95\%$ CI around $90\%$ (\NoCP{} omitted: $4\text{--}34\%$ under mismatch).}
  \label{fig:peg-results}
\end{figure}

\begin{figure}[t!]
  \centering
  \includegraphics[width=\columnwidth]{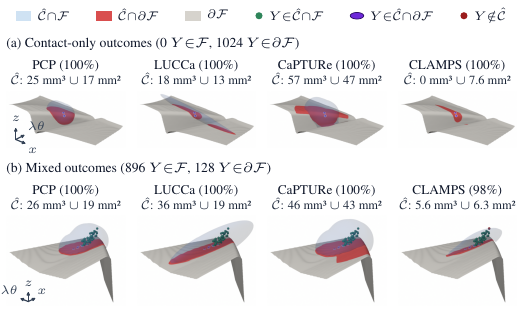}
  \caption{3-D $\mathrm{SE}(2)$ peg regions ($\anglescale = 25\,\text{mm/rad}$): (a)~socket face ($1.7\text{--}6.1\times$ smaller area) and (b)~edge ($4.7\text{--}8.2\times$ smaller vol., $3.0\text{--}6.8\times$ smaller area).}
  \label{fig:peg-3d-regions}
\end{figure}

\looseness=-1 Calibrating on $\abs{\calibset} = 64\text{k}$ transitions and evaluating $10\text{k}$ cases at full mismatch level~5 (Table~\ref{tab:peg-regions}), \NoCP{} undercovers, \PCP{}/\LUCCa{} fail~\eqref{eq:mode-coverage} on opposite modes with high leakage, and \CaPTURe{} meets~\eqref{eq:mode-coverage} only with severe free leakage and up to $6.25\times$ size. \Ball{} hits \NoCP{}'s leakage floor~(\ref{des:d2}) yet is far less volume-efficient than \ours{} by ignoring uncertainty anisotropy~(\ref{des:d1}). Across mismatch levels $1\text{--}5$ (Fig.~\ref{fig:peg-results}), \NoCP{} undercovers, \PCP{} misses $\freeset$, \LUCCa{} is tight initially ($0\text{--}1$) before inflating under geometric mismatch ($2\text{--}4$) and missing $\contactset$, while \CaPTURe{}/\Ball{} remain substantially less volume-efficient than \ours{}. \ours{} flattens onto the socket face and separates edge outcomes (Fig.~\ref{fig:peg-3d-regions}). Merging a $67$-leaf tree into $66$ groups cuts $+\infty$ collapse (from $2.61\%$ to $0.0\%$, with $90.9\%$ cov.,~(\ref{des:d3})).
\begin{table}[b!]
  \centering
  \caption{Peg insertion regions ($10\text{k}$ test cases, full mismatch level 5).}
  \label{tab:peg-regions}
  {\footnotesize\setlength{\tabcolsep}{4.6pt}
  \input{generated/c64k_nonempty_table}}
\end{table}

\begin{figure}[t!]
  \centering
  \includegraphics[width=\columnwidth]{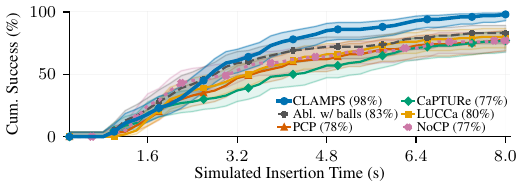}
    \caption{Closed-loop peg insertion ($100$ episodes, $95\%$ bands, $p < 0.001$ vs.\ \ours{}). Numbers in parentheses show final success rates (at $t = 8.0\,\text{s}$).}
  \label{fig:peg-closedloop}
\end{figure}

\looseness=-1 For closed-loop insertion at full mismatch level~5 (Fig.~\ref{fig:peg-closedloop}), the planner maintains candidate socket poses, pruning any pose whose $\CPregion$ does not contain the observed next peg configuration, while MPC plans over remaining poses to avoid wedging.
\ours{}'s tighter, mode-separated regions prune false poses faster while keeping the true pose, achieving $98\%$ success and faster insertions than all baselines and the ablation.

\subsection{Ongoing and Planned Experiments}
\label{sec:planned}

\begin{wrapfigure}[9]{r}{0.36\columnwidth}
  \centering
  \includegraphics[width=0.35\columnwidth]{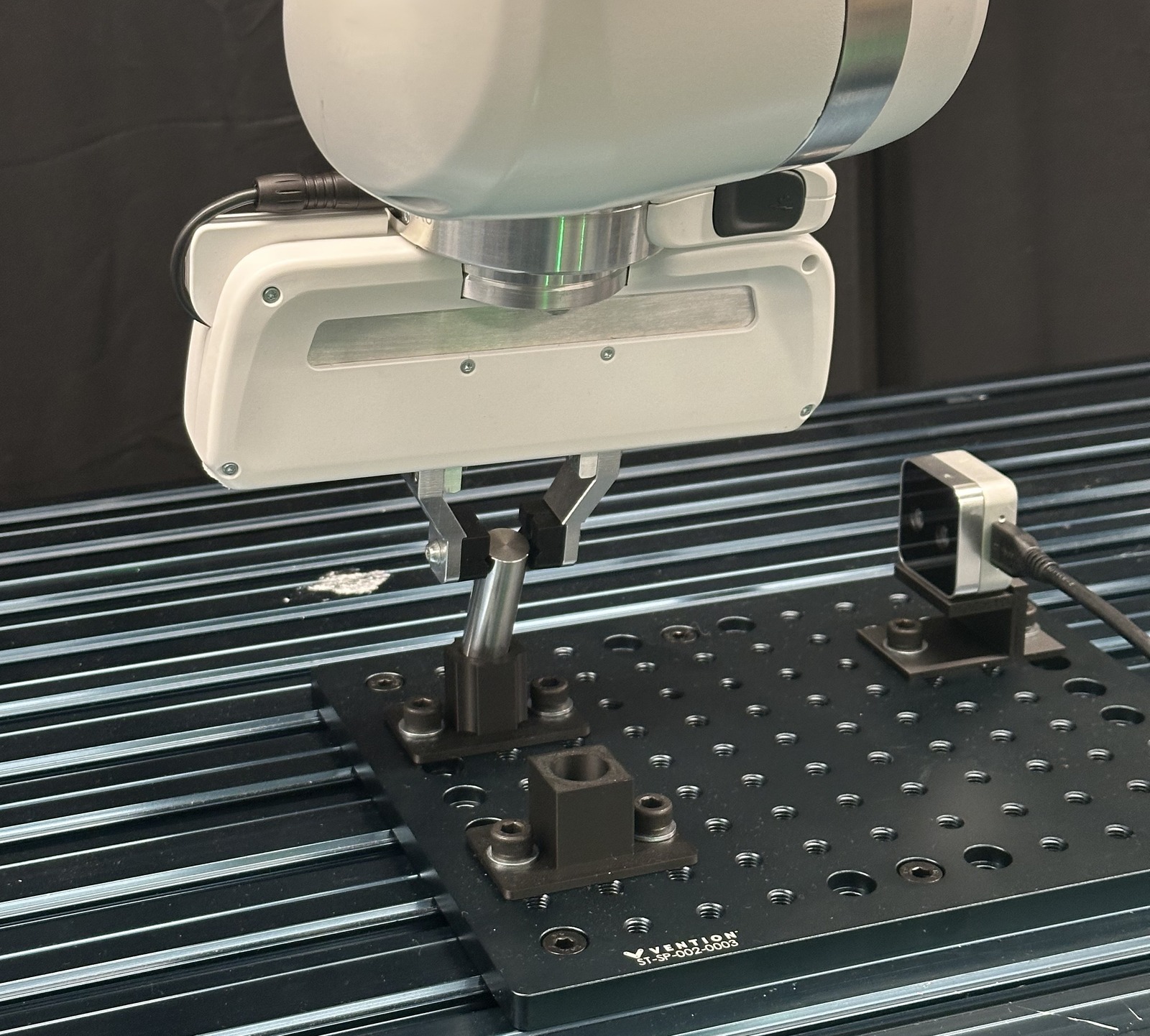}
  \caption{Franka peg testbed.}
  \label{fig:franka-setup}
\end{wrapfigure}
\looseness=-1 For the full paper, we will validate \ours{} on a Franka peg task (Fig.~\ref{fig:franka-setup}) under unmodeled friction, compliance, and grasp mismatch.
We will collect real-world calibration transitions and evaluate closed-loop insertion against conformal baselines.
Ongoing ablations test particle count $L$ (runtime vs.\ tightness) and calibration budget $n$ (merging in low-data regimes).

\section{Conclusion}
\label{sec:conclusion}

\looseness=-1 \ours{} calibrates particle-based state predictors into tight trans-dimensional regions with per-mode coverage~\eqref{eq:mode-coverage} and higher planning success. Our score, local ellipsoids, and merging guarantee~\eqref{eq:mode-coverage} while addressing~(\ref{des:d1})--(\ref{des:d3}) without requiring contact taxonomies or grids. 

\noindent\textbf{AI Disclosure.} Proofs were formalized with Claude Fable~5.2, verified in Lean~4, and will be released with the full paper. 

\clearpage
\balance
{\interlinepenalty=10000
\bibliographystyle{plainnat}
\bibliography{references}}

\end{document}

%% file: preamble.tex
\newtheorem{theorem}{Theorem}

\newtheorem{assumption}{Assumption}

\newcommand{\Cspace}{\mathcal{Q}}
\newcommand{\Cfeas}{\mathcal{Q}_{\mathrm{feas}}}
\newcommand{\freeset}{\mathcal{F}}
\newcommand{\contactset}{\partial\freeset}
\newcommand{\signedsep}{\mathrm{sd}}

\newcommand{\anglescale}{\lambda}

\newcommand{\mode}{\mathsf{m}}
\newcommand{\trueDyn}{f}
\newcommand{\approxDyn}{\hat{f}}
\newcommand{\state}{s}
\newcommand{\config}{q}
\newcommand{\action}{a}

\newcommand{\CPinput}{X}
\newcommand{\CPoutput}{Y}
\newcommand{\cloud}{\hat{\mathcal{Y}}}
\newcommand{\particle}{\hat{y}}
\newcommand{\CPregion}{\hat{\mathcal{C}}}
\newcommand{\CPthreshold}{\hat{\tau}}
\newcommand{\scoreFunc}{r}
\newcommand{\scoreVal}{R}
\newcommand{\failureRate}{\upalpha}
\newcommand{\calibset}{\mathcal{D}_{\mathrm{cal}}}
\newcommand{\fitset}{\mathcal{D}_{\mathrm{fit}}}
\newcommand{\cpset}{\mathcal{D}_{\mathrm{cp}}}
\newcommand{\Prob}{\mathbb{P}}

\newcommand{\knn}{k_{\mathrm{nn}}}
\newcommand{\leaf}{\ell}
\newcommand{\cat}{g}
\newcommand{\mergeRule}{\mathcal{M}}
\newcommand{\mergedGroup}{G}
\newcommand{\bag}{B}

\newcommand{\ours}{CLAMPS}
\newcommand{\oursLong}{Conformal Local Anisotropic Manifold-aware Prediction Sets}
\newcommand{\oursTab}{\ours{} (ours)}
\newcommand{\LUCCa}{LUCCa}
\newcommand{\PCP}{PCP}
\newcommand{\CaPTURe}{CaPTURe}
\newcommand{\Ball}{Ablation w/ balls}
\newcommand{\NoCP}{NoCP}

\newcommand{\norm}[1]{\lVert #1 \rVert}
\newcommand{\abs}[1]{\lvert #1 \rvert}
\newcommand{\transpose}{\top}

\makeatletter
\newcommand{\deslabel}[2]{\phantomsection\textbf{(#2)}\def\@currentlabel{#2}\label{#1}}
\makeatother

\AtBeginDocument{%
  \setlength{\abovedisplayskip}{4pt plus 1pt minus 1pt}%
  \setlength{\belowdisplayskip}{4pt plus 1pt minus 1pt}%
  \setlength{\abovedisplayshortskip}{2pt plus 1pt minus 1pt}%
  \setlength{\belowdisplayshortskip}{2pt plus 1pt minus 1pt}%
  \setlength{\textfloatsep}{3.5pt plus 1pt minus 1pt}%
  \setlength{\dbltextfloatsep}{3.5pt plus 1pt minus 1pt}%
  \setlength{\floatsep}{5.0pt plus 1pt minus 1pt}%
  \setlength{\intextsep}{3.5pt plus 1pt minus 1pt}%
  \setlength{\abovecaptionskip}{0pt}%
  \setlength{\belowcaptionskip}{0pt}%
}

\makeatletter
\long\def\@makecaption#1#2{%
  \ifx\@captype\@IEEEtablestring%
    \footnotesize\setbox\@tempboxa\hbox{\normalfont\footnotesize {#1:}~~ #2}%
    \ifdim \wd\@tempboxa >\hsize%
      \setbox\@tempboxa\hbox{\normalfont\footnotesize {#1:}~~ }%
      \parbox[t]{\hsize}{\normalfont\footnotesize\noindent\unhbox\@tempboxa#2}\par%
    \else%
      \hbox to\hsize{\normalfont\footnotesize\hfil\box\@tempboxa\hfil}%
    \fi%
    \@IEEEtablecaptionsepspace%
  \else%

    \setbox\@tempboxa\hbox{\normalfont\footnotesize {#1.}~~ #2}%
    \ifdim \wd\@tempboxa >\hsize%
      \setbox\@tempboxa\hbox{\normalfont\footnotesize {#1.}~~ }%
      \parbox[t]{\hsize}{\normalfont\footnotesize\noindent\unhbox\@tempboxa#2}%
    \else%
      \ifCLASSOPTIONconference \hbox to\hsize{\normalfont\footnotesize\hfil\box\@tempboxa\hfil}%
      \else \hbox to\hsize{\normalfont\footnotesize\box\@tempboxa\hfil}%
      \fi%
    \fi%
  \fi}
\makeatother

%% file: generated/marble_regions_table.tex
\ifdefined\pubkittablebox\else\newsavebox\pubkittablebox\fi\sbox\pubkittablebox{\begin{tabular}{@{}l*{6}{c}@{}}
\toprule
 & \multicolumn{2}{c}{Cov. (\%)} & \multicolumn{2}{c}{Size ($\times$\,\ours{})} & \multicolumn{2}{c}{Leak (\%)}\\ \cmidrule(lr){2-3}\cmidrule(lr){4-5}\cmidrule(lr){6-7}
Method & Free & Cont. & Free $\downarrow$ & Cont. $\downarrow$ & Free $\downarrow$ & Cont. $\downarrow$\\
\midrule
\NoCP{} & \cellcolor[HTML]{FFBBCC}\phantom{18}\llap{18}\rlap{.5}\phantom{.5} & \cellcolor[HTML]{FFBBCC}\phantom{34}\llap{34}\rlap{.9}\phantom{.9} & \phantom{0}\llap{0}\rlap{.06}\phantom{.06} & \phantom{0}\llap{0}\rlap{.18}\phantom{.18} & \phantom{22}\llap{22}\rlap{.6}\phantom{.6} & \phantom{60}\llap{6}\rlap{.2}\phantom{.2}\\
\midrule
\PCP{}~\cite{wang2023pcp} & \cellcolor[HTML]{FFBBCC}\phantom{18}\llap{88}\rlap{.6}\phantom{.5} & \cellcolor[HTML]{EEEEBB}\phantom{34}\llap{95}\rlap{.3}\phantom{.9} & \phantom{0}\llap{3}\rlap{.92}\phantom{.06} & \phantom{0}\llap{2}\rlap{.39}\phantom{.18} & \phantom{22}\llap{96}\rlap{.5}\phantom{.6} & \phantom{60}\llap{60}\rlap{.1}\phantom{.2}\\
\LUCCa{}~\cite{marques2026lucca} & \phantom{18}\llap{89}\rlap{.8}\phantom{.5} & \cellcolor[HTML]{EEEEBB}\phantom{34}\llap{93}\rlap{.3}\phantom{.9} & \phantom{0}\llap{1}\rlap{.95}\phantom{.06} & \phantom{0}\llap{1}\rlap{.48}\phantom{.18} & \phantom{22}\llap{98}\rlap{.0}\phantom{.6} & \phantom{60}\llap{55}\rlap{.1}\phantom{.2}\\
\CaPTURe{}~\cite{marques2026capture} & \phantom{18}\llap{89}\rlap{.9}\phantom{.5} & \cellcolor[HTML]{EEEEBB}\phantom{34}\llap{93}\rlap{.1}\phantom{.9} & \phantom{0}\llap{1}\rlap{.79}\phantom{.06} & \phantom{0}\llap{1}\rlap{.11}\phantom{.18} & \phantom{22}\llap{95}\rlap{.8}\phantom{.6} & \phantom{60}\llap{44}\rlap{.0}\phantom{.2}\\
\midrule
\Ball{} & \phantom{18}\llap{90}\rlap{.0}\phantom{.5} & \phantom{34}\llap{90}\rlap{.9}\phantom{.9} & \phantom{0}\llap{1}\rlap{.90}\phantom{.06} & \phantom{0}\llap{1}\rlap{.21}\phantom{.18} & \phantom{22}\llap{\textbf{\boldmath 22}}\rlap{\textbf{\boldmath .6}}\phantom{.6} & \phantom{60}\llap{\textbf{\boldmath 6}}\rlap{\textbf{\boldmath .2}}\phantom{.2}\\
\oursTab{} & \phantom{18}\llap{89}\rlap{.8}\phantom{.5} & \phantom{34}\llap{90}\rlap{.1}\phantom{.9} & \phantom{0}\llap{\textbf{\boldmath 1}}\rlap{\textbf{\boldmath .00}}\phantom{.06} & \phantom{0}\llap{\textbf{\boldmath 1}}\rlap{\textbf{\boldmath .00}}\phantom{.18} & \phantom{22}\llap{\textbf{\boldmath 22}}\rlap{\textbf{\boldmath .6}}\phantom{.6} & \phantom{60}\llap{\textbf{\boldmath 6}}\rlap{\textbf{\boldmath .2}}\phantom{.2}\\
\bottomrule
\end{tabular}}\usebox\pubkittablebox\par\vspace{3pt}\noindent\parbox{\wd\pubkittablebox}{\footnotesize Red/yellow: below/above 95\% CI around 90\% target. Bold: best calibrated.}

%% file: generated/marble_planning_table.tex
\ifdefined\pubkittablebox\else\newsavebox\pubkittablebox\fi\sbox\pubkittablebox{\begin{tabular}{@{}l@{\hspace{4pt}}c@{\hspace{5pt}}ccc@{\hspace{5pt}}c@{\hspace{5pt}}c@{}}
\toprule
Metric & \NoCP{} & \begin{tabular}[c]{@{}c@{}}\PCP{}\\\cite{wang2023pcp}\end{tabular} & \begin{tabular}[c]{@{}c@{}}\LUCCa{}\\\cite{marques2026lucca}\end{tabular} & \begin{tabular}[c]{@{}c@{}}\CaPTURe{}\\\cite{marques2026capture}\end{tabular} & \begin{tabular}[c]{@{}c@{}}Abl.\\w/ balls\end{tabular} & \begin{tabular}[c]{@{}c@{}}\ours{}\\(ours)\end{tabular}\\
\midrule
Success (\%) $\uparrow$ & $18^{***}$ & $0^{***}$ & $0^{***}$ & $68^{***}$ & $50^{***}$ & \textbf{\boldmath $97$}\\
Fell/Timeout (\%) $\downarrow$ & $82{/}0$ & $2{/}98$ & $0{/}100$ & $32{/}0$ & $2{/}48$ & \textbf{\boldmath $3{/}0$}\\
Time (s) $\downarrow$ & $11.2{\pm}0.8$ & -- & -- & $14.3{\pm}3.1$ & $33.8{\pm}13.4$ & $12.8{\pm}1.3$\\
\bottomrule
\end{tabular}}\usebox\pubkittablebox\par\vspace{3pt}\noindent\parbox{\wd\pubkittablebox}{\footnotesize $^{***}\,p < 0.001$ vs.\ \ours{}. Time: mean $\pm$ std (succ.). Bold: best.}

%% file: generated/c64k_nonempty_table.tex
\ifdefined\pubkittablebox\else\newsavebox\pubkittablebox\fi\sbox\pubkittablebox{\begin{tabular}{@{}l*{6}{c}@{}}
\toprule
 & \multicolumn{2}{c}{Cov. (\%)} & \multicolumn{2}{c}{Size ($\times$\,\ours{})} & \multicolumn{2}{c}{Leak (\%)}\\ \cmidrule(lr){2-3}\cmidrule(lr){4-5}\cmidrule(lr){6-7}
Method & Free & Cont. & Free $\downarrow$ & Cont. $\downarrow$ & Free $\downarrow$ & Cont. $\downarrow$\\
\midrule
\NoCP{} & \cellcolor[HTML]{FFBBCC}\phantom{14}\llap{14}\rlap{.7}\phantom{.7} & \cellcolor[HTML]{FFBBCC}\phantom{31}\llap{31}\rlap{.0}\phantom{.0} & \phantom{0}\llap{0}\rlap{.05}\phantom{.05} & \phantom{17}\llap{0}\rlap{.07}\phantom{.07} & \phantom{100}\llap{2}\rlap{.9}\phantom{.9} & \phantom{28}\llap{1}\rlap{.4}\phantom{.4}\\
\midrule
\PCP{}~\cite{wang2023pcp} & \cellcolor[HTML]{FFBBCC}\phantom{14}\llap{83}\rlap{.9}\phantom{.7} & \cellcolor[HTML]{EEEEBB}\phantom{31}\llap{96}\rlap{.0}\phantom{.0} & \phantom{0}\llap{3}\rlap{.96}\phantom{.05} & \phantom{17}\llap{17}\rlap{.44}\phantom{.07} & \phantom{100}\llap{100}\rlap{.0}\phantom{.9} & \phantom{28}\llap{28}\rlap{.1}\phantom{.4}\\
\LUCCa{}~\cite{marques2026lucca} & \cellcolor[HTML]{EEEEBB}\phantom{14}\llap{95}\rlap{.7}\phantom{.7} & \cellcolor[HTML]{FFBBCC}\phantom{31}\llap{83}\rlap{.9}\phantom{.0} & \phantom{0}\llap{2}\rlap{.48}\phantom{.05} & \phantom{17}\llap{0}\rlap{.83}\phantom{.07} & \phantom{100}\llap{100}\rlap{.0}\phantom{.9} & \phantom{28}\llap{36}\rlap{.2}\phantom{.4}\\
\CaPTURe{}~\cite{marques2026capture} & \phantom{14}\llap{90}\rlap{.4}\phantom{.7} & \phantom{31}\llap{90}\rlap{.2}\phantom{.0} & \phantom{0}\llap{6}\rlap{.25}\phantom{.05} & \phantom{17}\llap{4}\rlap{.61}\phantom{.07} & \phantom{100}\llap{100}\rlap{.0}\phantom{.9} & \phantom{28}\llap{51}\rlap{.7}\phantom{.4}\\
\midrule
\Ball{} & \phantom{14}\llap{89}\rlap{.6}\phantom{.7} & \phantom{31}\llap{90}\rlap{.8}\phantom{.0} & \phantom{0}\llap{6}\rlap{.36}\phantom{.05} & \phantom{17}\llap{5}\rlap{.48}\phantom{.07} & \phantom{100}\llap{\textbf{\boldmath 2}}\rlap{\textbf{\boldmath .9}}\phantom{.9} & \phantom{28}\llap{\textbf{\boldmath 1}}\rlap{\textbf{\boldmath .4}}\phantom{.4}\\
\oursTab{} & \phantom{14}\llap{89}\rlap{.6}\phantom{.7} & \phantom{31}\llap{90}\rlap{.5}\phantom{.0} & \phantom{0}\llap{\textbf{\boldmath 1}}\rlap{\textbf{\boldmath .00}}\phantom{.05} & \phantom{17}\llap{\textbf{\boldmath 1}}\rlap{\textbf{\boldmath .00}}\phantom{.07} & \phantom{100}\llap{\textbf{\boldmath 2}}\rlap{\textbf{\boldmath .9}}\phantom{.9} & \phantom{28}\llap{\textbf{\boldmath 1}}\rlap{\textbf{\boldmath .4}}\phantom{.4}\\
\bottomrule
\end{tabular}}\usebox\pubkittablebox\par\vspace{3pt}\noindent\parbox{\wd\pubkittablebox}{\footnotesize Red/yellow: below/above 95\% CI around 90\% target. Bold: best calibrated.}